\documentclass[11pt,a4paper]{article}
\usepackage[T1]{fontenc}
\usepackage[utf8]{inputenc}

\usepackage[margin=1in]{geometry}
\usepackage{microtype,booktabs,tabularx,array}
\usepackage[hidelinks]{hyperref}
\usepackage{xurl}
\newcommand{\shift}[6]{\subsection*{Representational Shift #1}\noindent\textbf{Original representation:} #2\par\smallskip\noindent\textbf{Assumption challenged:} #3\par\smallskip\noindent\textbf{Alternative representation:} #4\par\smallskip\noindent\textbf{Questions and interventions:} #5\par\smallskip\noindent\textbf{Limit:} #6\par\medskip}
\newcommand{\proposition}[3]{\par\medskip\noindent\textbf{P#1 --- #2.} \emph{#3}\par\medskip}
\title{Smoke on the AI Waters: Benevolent Intentions, Unintended Consequences\\[6pt]\large A Perspective on AI Alignment through Representational Shifts}
\author{Augusto Camargo\\\small\paperaffiliation}
\date{}
\hypersetup{
pdftitle={Smoke on the AI Waters: Benevolent Intentions, Unintended Consequences. A Perspective on AI Alignment through Representational Shifts},
pdfauthor={Augusto Camargo},
pdfsubject={Technical alignment and institutional governance},
pdfkeywords={AI alignment, AI safety, normative alignment, AI governance, institutional accountability, representational shifts, human agency, epistemic dispossession}
}

\usepackage{newpxtext,newpxmath}
\usepackage{fontspec}
\usepackage{tgheros}
\usepackage[table]{xcolor}
\definecolor{AcademicInk}{HTML}{111111}
\definecolor{AcademicGray}{HTML}{555555}
\definecolor{AcademicPale}{HTML}{F5F5F5}
\definecolor{AcademicRule}{HTML}{BBBBBB}
\usepackage{titlesec,fancyhdr,caption,enumitem,etoolbox,needspace,float}
\usepackage[skins]{tcolorbox}
\usepackage{tikz}
\usetikzlibrary{arrows.meta,calc}
\titleformat{\section}{\rmfamily\bfseries\large\color{AcademicInk}}{\thesection}{0.7em}{}
\titleformat{\subsection}{\rmfamily\bfseries\normalsize\color{AcademicInk}}{\thesubsection}{0.7em}{}
\titlespacing*{\section}{0pt}{20pt}{9pt}
\titlespacing*{\subsection}{0pt}{15pt}{6pt}
\setlist{topsep=5pt,itemsep=3pt,parsep=0pt,leftmargin=1.6em}
\fancypagestyle{plain}{\fancyhf{}\fancyfoot[R]{\rmfamily\footnotesize\color{AcademicGray}\thepage}}
\renewcommand{\maketitle}{%
  \thispagestyle{plain}
  \noindent{\rmfamily\bfseries\fontsize{24}{29}\selectfont\color{AcademicInk}Smoke on the AI Waters\par}
  \vspace{7pt}
  \noindent{\rmfamily\fontsize{16}{20}\selectfont Benevolent Intentions, Unintended Consequences\par}
  \vspace{8pt}
  \noindent{\rmfamily\itshape\fontsize{11}{15}\selectfont A Perspective on AI Alignment through Representational Shifts\par}
  \vspace{16pt}
  \noindent{\rmfamily\small Augusto Camargo\par}
  \vspace{3pt}
  \noindent{\rmfamily\footnotesize ORCID: \href{https://orcid.org/0000-0001-5122-5937}{0000-0001-5122-5937}\par}
  \vspace{5pt}
  \noindent{\rmfamily\footnotesize\paperaffiliation\par}
  \vspace{20pt}
}
\renewenvironment{abstract}{%
  \noindent{\rmfamily\bfseries\small\color{AcademicInk}Abstract}\par\vspace{5pt}
  \begingroup\small\setlength{\parindent}{0pt}\setlength{\parskip}{5pt}
}{\par\endgroup\vspace{9pt}}
\renewcommand{\shift}[6]{%
  \begin{tcolorbox}[enhanced,colback=white,colframe=AcademicRule,boxrule=0pt,
    borderline west={0.5pt}{0pt}{AcademicRule},arc=0pt,outer arc=0pt,
    left=11pt,right=11pt,top=9pt,bottom=9pt,before skip=13pt,after skip=12pt]
  {\rmfamily\bfseries\small\color{AcademicInk}Representational Shift #1}\par\smallskip
  \small\setlength{\parindent}{0pt}\setlength{\parskip}{4pt}
  \textbf{Original representation:} #2\par
  \textbf{Assumption challenged:} #3\par
  \textbf{Alternative representation:} #4\par
  \textbf{Questions and interventions:} #5\par
  \textbf{Limit:} #6
  \end{tcolorbox}}
\renewcommand{\proposition}[3]{%
  \par\addvspace{10pt}\Needspace{3\baselineskip}
  \noindent\textbf{P#1 --- #2.}\enspace\emph{#3}\par\addvspace{10pt}}
\AtBeginEnvironment{thebibliography}{\fontsize{9.3}{10}\selectfont\raggedright\setlength{\parskip}{0pt}\interlinepenalty=10000}
\apptocmd{\thebibliography}{\setlength{\itemsep}{1pt}}{}{}
\newcommand{\paperaffiliation}{Department of Computer Science\\
Institute of Mathematics and Statistics, University of S\~{a}o Paulo (IME-USP)\\
S\~{a}o Paulo, Brazil}

\begin{document}
\maketitle
\begin{abstract}
AI alignment involves both constraining autonomous systems to intended behavior and deciding whose intentions and values should guide them. Technical control and independent safety evaluation do not, by themselves, establish the legitimacy of those decisions. This perspective connects debates on AI safety and normative alignment with questions of institutional accountability, human agency, and control over knowledge.

Through seven representational shifts drawing on sociology, industrial history, urban planning, oncology, and philosophy of technology, the article develops a conceptual synthesis of technical alignment and institutional governance. The tobacco precedent separates declared benevolence from independently supported assurance; urban planning distinguishes operational safety from contested social purposes; oncology motivates differentiated monitoring of heterogeneous risks. A dialogue with philosophy of technology asks how this institutional account bears on human agency and, drawing on a published talk abstract, epistemic dispossession. Each shift records an original representation, an assumption challenged, an alternative representation, newly accessible questions or interventions, and the limits of the reframing.

The synthesis makes explicit a definition--matching distinction, five conceptual propositions, and a Dual Alignment Framework for examining specified system behavior alongside the governance of institutions that select and revise objectives. Building on existing work on normative and technical alignment, it argues that reliable behavior and legitimate objective-setting require distinct but interacting forms of scrutiny. The framework organizes questions and evidence for AI governance; the analogies establish neither industry equivalence nor the effectiveness of proposed interventions. It is an analytical instrument, not an empirically validated solution to alignment.
\end{abstract}
\noindent\textbf{Keywords:} AI alignment, AI safety, normative alignment, AI governance, institutional accountability, representational shifts, human agency, epistemic dispossession.

\section{Smoke on the Water}
On December 4, 1971, during a Frank Zappa concert at the Montreux Casino in Switzerland, a member of the audience discharged a flare gun. The resulting fire destroyed the building. Members of Deep Purple, who had travelled to Montreux to record an album, witnessed the aftermath. The event became the inspiration for one of the most recognizable songs in rock history: \emph{Smoke on the Water} \cite{simpson2025}.

There is no need to assume that the individual intended to destroy the casino. What matters is that the consequences of the action extended far beyond whatever its original intention might have been.

The distinction between intention and consequence is central to this perspective.

Thirty-five years before the Montreux incident, sociologist Robert K. Merton had already examined the unanticipated consequences of purposeful social action \cite{merton1936}. Human actions, even when informed by explicit objectives and apparently rational decisions, can produce outcomes that extend beyond the intentions and knowledge of those responsible for them.

Artificial intelligence does not escape this condition.

The contemporary AI industry frequently presents its technological ambitions alongside declarations of responsibility, safety, and commitment to humanity. There is no particular reason to assume that these declarations are necessarily insincere. There is, however, equally little reason to treat their sincerity as evidence of the safety or social legitimacy of the resulting technologies.

The problem extends beyond the intentions of individual researchers, entrepreneurs, or executives. Organizations operate within economic structures, competitive environments, regulatory arrangements, and institutional incentives that may produce consequences inconsistent with the intentions of their members.

The history of the tobacco industry offers a particularly consequential precedent. Its public declarations of concern for human health coexisted with documented efforts to manipulate scientific research and public perceptions of risk.

The title connects three meanings of smoke: an apparently unintended fire, the tobacco industry's conflict with public welfare, and narratives of institutional benevolence. The third meaning concerns how such narratives may obscure underlying conflicts of interest.

Rather than beginning with the assumption that artificial intelligence presents an entirely unprecedented governance challenge, this perspective begins with a different question:

What might become visible if we represent the AI alignment problem through structures of knowledge that humanity has already developed elsewhere?

This perspective develops seven bounded shift records and a Dual Alignment Framework for examining reliable system behavior alongside the institutional processes that authorize and revise its objectives.

\section{Representational Shifts as an Investigative Approach}
The comparison draws on sociology, industrial history, urban planning, and oncology to examine how different framings change the questions asked about AI alignment. Each shift uses an ordered record of five fields:
\[
RS_i=(R_o,A_c,R_a,Q_n,L), \qquad i=1,\ldots,7.
\]
Here $i$ identifies the record. $R_o$ names the original representation; $A_c$ states the assumption being challenged. $R_a$ gives the alternative representation; $Q_n$ identifies newly accessible questions or interventions. $L$ records the limits of the reframing. These entries are descriptions, not numerical variables or scores. The challenged assumptions are analytical formulations examined by this article, not positions attributed to particular authors or research programs.

The notation provides a reading aid: compare the new question in $Q_n$ with the assumption in $A_c$, then check the boundary stated in $L$. This organizes the comparison without claiming a mathematical model or a validated assessment procedure.

The seven records organize the progression of the argument. Propositions P1--P5 condense its main distinctions and conditions, while the Dual Alignment Framework brings them together as two interacting objects of evaluation (Figure~\ref{fig:dual}).

A problem is not independent of its representation. The way a problem is formulated influences which variables become relevant, which questions are considered legitimate, which disciplines are involved, and which classes of solutions are subsequently explored.

Larkin and Simon \cite{larkin1987} demonstrated that different representations of equivalent information can differ substantially in their computational usefulness. Gentner's structure-mapping theory \cite{gentner1983}, in turn, provides a framework for understanding how relational structures can be transferred between different domains through analogy.

Although these contributions originate in different research contexts, they support a broader investigative premise: changing the representation of a problem may change the intellectual operations available to those attempting to understand or solve it. Different representations may also introduce new distortions or obscure dimensions previously considered relevant.

The domains were selected to probe different questions---authority, incentives, social purposes, and adaptation---rather than through a systematic literature search. Consequently, the selection may privilege analogies favorable to the argument. The records are successive steps in this exploratory synthesis rather than independent tests of the framework.

A representational shift is not equivalent to a solution. Reframing a computational problem as a sociological problem does not resolve it. It may, however, reveal that certain questions cannot be adequately addressed through computational mechanisms alone. The synthesis makes no claim of conceptual priority or empirical superiority.

\section{Defining Alignment and Matching Objectives}
The AI alignment problem is often associated with the challenge of ensuring that increasingly capable artificial intelligence systems behave consistently with human intentions, interests, and values.

This formulation encompasses at least two analytically distinct but interacting problems.

The first consists of determining the behavior that an artificial intelligence system should exhibit. The second consists of ensuring that its actual behavior corresponds to that determination.

These problems are related, but they are not equivalent.

Following Gabriel's account of the interdependence of normative and technical alignment \cite{gabriel2020}, this article examines the institutions authorized to set objectives and the means of contesting or revising them.

For the purposes of this perspective, consider two components:
\begin{itemize}
\item \textbf{The definition problem:} determining what an AI system should pursue, respect, prohibit, or prioritize.
\item \textbf{The matching problem:} establishing correspondence between the system's behavior and the resulting specification.
\end{itemize}
Computational research can investigate how effectively systems satisfy particular specifications. It can develop training procedures, behavioral evaluations, verification mechanisms, and operational constraints.

However, determining which specification should be adopted introduces questions that are not reducible to computational performance.

Consider a hypothetical artificial intelligence system that can perfectly satisfy any specification provided to it. Assume that every technical challenge associated with its alignment has been resolved.

An immediate question remains: which specification should be provided?

Should the system prioritize individual liberty or collective welfare? Economic development or environmental preservation? Equality of opportunity or equality of outcomes? The interests of existing populations or those of future generations?

Even perfect computational matching would not resolve these questions. This is a thought experiment about sufficiency, not a claim that values can in practice be selected independently of technical design.

More importantly, the difficulty is not merely philosophical. It concerns the institutional processes through which particular interests become specifications, while others remain underrepresented or excluded.

The problem is consequently not exhausted by the search for a morally desirable objective. It also includes the distribution of authority to establish that objective.

A technically aligned system may faithfully implement a specification whose legitimacy is deeply contested.

Indeed, greater effectiveness in technical alignment could increase the capacity of an institution to impose its preferred representation of desirable behavior.

This possibility suggests that technical alignment and social legitimacy should not be treated as interchangeable properties.

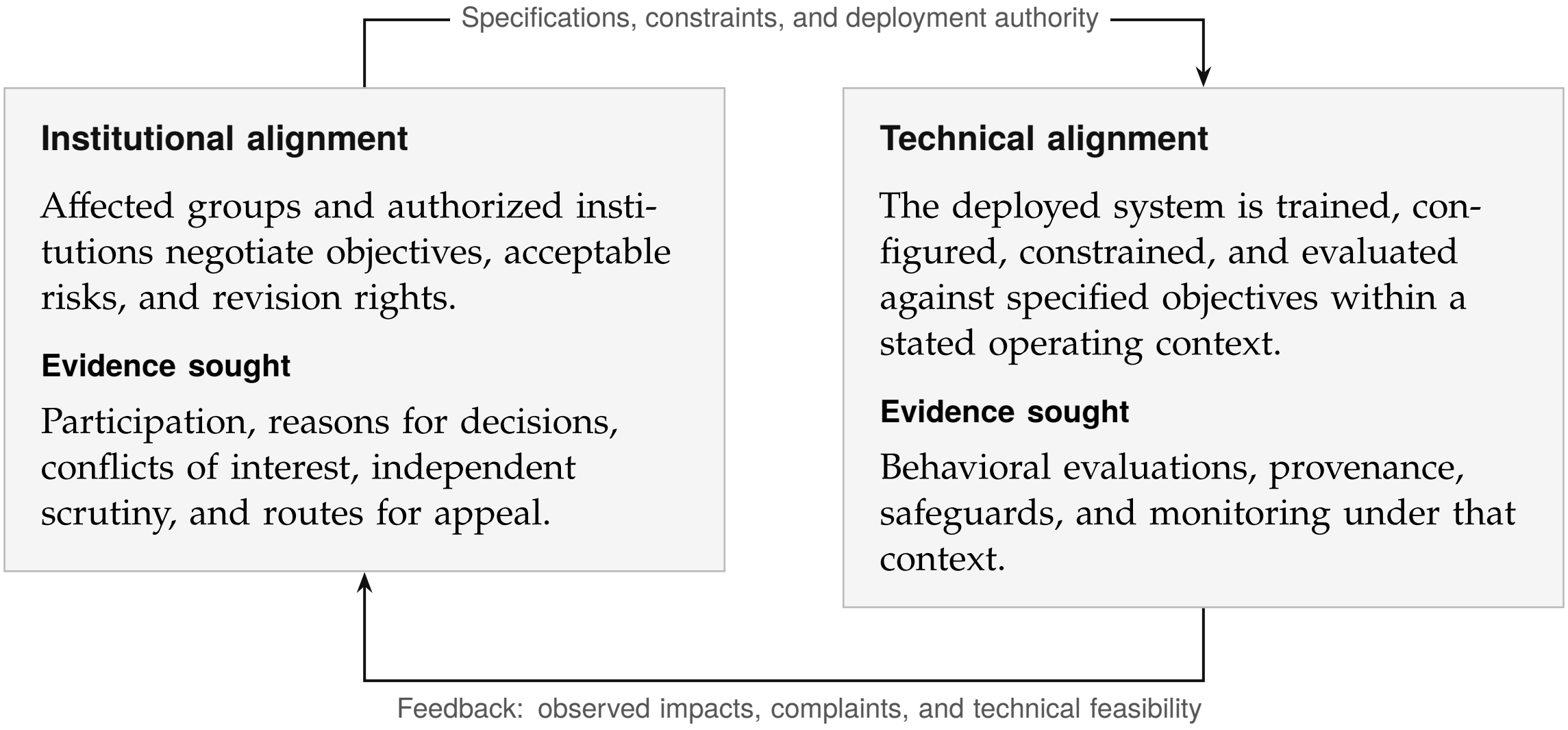
\begin{figure}[H]
\centering
\begin{tikzpicture}[
  panel/.style={draw=AcademicRule,fill=AcademicPale,line width=0.5pt,
    text width=6.25cm,inner sep=10pt,align=left,font=\small},
  flow/.style={-{Stealth[length=2mm]},draw=AcademicInk,line width=0.75pt},
  flowlabel/.style={font=\sffamily\scriptsize,text=AcademicGray,fill=white,inner sep=3pt}]
\node[panel,anchor=north west] (institution) at (0,0) {%
  {\sffamily\bfseries\color{AcademicInk}Institutional alignment}\par\medskip
  Affected groups and authorized institutions negotiate objectives, acceptable risks, and revision rights.\par\medskip
  {\sffamily\bfseries\footnotesize Evidence sought}\par\smallskip
  Participation, reasons for decisions, conflicts of interest, independent scrutiny, and routes for appeal.};
\node[panel,anchor=north west] (technical) at (8.1,0) {%
  {\sffamily\bfseries\color{AcademicInk}Technical alignment}\par\medskip
  The deployed system is trained, configured, constrained, and evaluated against specified objectives within a stated operating context.\par\medskip
  {\sffamily\bfseries\footnotesize Evidence sought}\par\smallskip
  Behavioral evaluations, provenance, safeguards, and monitoring under that context.};
\draw[flow] (institution.north) -- ++(0,0.65) -| (technical.north);
\node[flowlabel] at (7.5,0.65) {Specifications, constraints, and deployment authority};
\coordinate (baseline) at ($(technical.south)+(0,-0.7)$);
\draw[flow] (technical.south) -- (baseline) -| (institution.south);
\node[flowlabel,anchor=north,text width=13cm,align=center] at ($(baseline)+(-3.9,-0.05)$)
  {Feedback: observed impacts, complaints, and technical feasibility};
\end{tikzpicture}
\par\vspace{4pt}
\begin{minipage}{0.96\linewidth}\small
\textsf{\textbf{Feedback.}} Observed impacts and complaints inform institutional review, revised specifications, or withdrawal. Technical feasibility also constrains objective-setting.
\end{minipage}
\caption{The Dual Alignment Framework: two interacting objects of evaluation. Evidence of matching does not establish legitimate objective-setting; legitimate procedures do not establish reliable system behavior. This is a conceptual framework, not a validated governance architecture.}
\label{fig:dual}
\end{figure}

\proposition{1}{Definition--matching}{Evidence that a system matches a specification is insufficient, by itself, to establish the normative legitimacy of that specification.}
Institutional alignment here concerns accountable procedures for selecting and revising objectives, rather than agreement with a supposedly homogeneous societal preference. Figure~\ref{fig:dual} previews the two objects of evaluation developed through the following representational shifts.

\shift{1}{A predominantly computational alignment problem.}{Successful matching would settle what should be matched.}{Interacting definition and matching problems.}{Who authorizes the specification, and how can affected groups contest it?}{The distinction is analytical; technical design and normative choices constrain one another.}
Read as $RS_1$, the original framing ($R_o$) treats alignment predominantly as a computational task. The challenged assumption ($A_c$) is that successful matching settles what should be matched. Separating definition from matching ($R_a$) opens the question ($Q_n$) of who can authorize and contest the specification. The limit ($L$) keeps this distinction analytical: technical design and normative choices remain interdependent.
This distinction does not diminish the importance of technical AI safety research. It instead establishes the limits of what its success can demonstrate.

\section{There Is No Agenda-Free Society}
The aspiration to develop artificial intelligence systems without agendas is understandable. Such an aspiration, however, encounters an immediate difficulty: there is no agenda-free society.

Societies are composed of individuals, organizations, governments, economic groups, cultural communities, and institutions whose interests frequently diverge.

Some agendas are explicit. Others are implicit. Some are publicly negotiated, while others operate through institutional arrangements that are rarely visible to those affected by them.

Moreover, these agendas are not equally represented.

The capacity to define acceptable behavior, establish technical standards, finance research, influence regulation, and distribute technological infrastructure is asymmetrically concentrated.

The question is therefore not simply whether artificial intelligence should possess an agenda, but how competing social agendas become embedded within technological systems.

A model's training data constitute a particular representation of the world. Its optimization objectives establish priorities. Its evaluation criteria distinguish desirable from undesirable behavior. Its deployment environment defines capabilities and restrictions.

Each of these decisions reflects choices made within specific institutional contexts.

Even a deliberate attempt to remove agendas from an artificial intelligence system would require determining which behaviors constitute manifestations of an agenda and which represent acceptable neutrality.

That determination is itself consequential.

The literature on AI ethics provides evidence of both convergence and divergence among normative frameworks. Jobin, Ienca, and Vayena \cite{jobin2019} identified recurring ethical principles across different AI ethics guidelines while also documenting considerable variation in their interpretation and implementation.

Contemporary work on pluralistic alignment similarly recognizes that human preferences cannot always be represented by a single homogeneous objective \cite{sorensen2024}.

These contributions place pluralism within contemporary alignment research. Nevertheless, accommodating plural preferences computationally does not necessarily resolve questions concerning the distribution of power among those preferences.

Who determines which groups are represented?

Who establishes the mechanisms through which their preferences are aggregated?

Who decides which preferences are legitimate, which are negotiable, and which must be excluded?

These are sociological and institutional questions, even when their implementation requires computational mechanisms.

Historically, societies have not suspended technological development until such conflicts were resolved. The production of weapons, alcohol, fossil fuels, and other consequential technologies has continued despite persistent disagreements regarding their legitimacy, distribution, and acceptable risks.

This observation does not establish that continued development is always desirable. Nor does it exclude the possibility of justified prohibitions or temporary restrictions.

It does, however, challenge the expectation that resolving competing agendas can generally constitute a prerequisite for technological activity.

Societies have developed institutions precisely because their members do not share a universally consistent set of objectives.

\shift{2}{Human values as a unified alignment target.}{Aggregation can stand in for decisions about representation and authority.}{Plural, evolving interests with unequal institutional influence.}{Who is included in objective-setting, aggregation, and appeal?}{Pluralism alone supplies neither an aggregation rule nor a criterion of legitimate exclusion.}
The relevant question is no longer exclusively how artificial intelligence can be aligned with humanity.

It is also how particular representations of humanity acquire the authority to govern artificial intelligence.

Here, \emph{representational power} denotes the capacity to shape which descriptions, stakeholders, risks, and interventions enter an authoritative account of a problem. The term names an analytical focus, not a claim to have originated the study of framing or power.
\proposition{2}{Representational power}{Control over authoritative problem representations can restrict which questions and interventions receive consideration.}
Assessing this possibility requires examining agenda-setting and exclusion in particular institutions; the proposition does not establish how frequently such restriction occurs.

\section{The Tobacco Precedent}
On January 4, 1954, major American tobacco companies published \emph{A Frank Statement to Cigarette Smokers}, a public declaration that contested emerging evidence linking smoking to cancer while pledging concern for public health \cite{tobacco1954}.

The companies stated:
\begin{quote}
We accept an interest in people's health as a basic responsibility, paramount to every other consideration in our business.
\end{quote}
The declaration expressed a commitment to scientific investigation and public welfare.

Subsequent historical research documented extensive efforts by the tobacco industry to influence scientific investigations, shape public interpretations of evidence, and preserve favorable conditions for its commercial activities \cite{bero2005}.

The significance of this historical episode extends beyond the tobacco industry itself.

It demonstrates that institutional declarations of benevolence cannot independently establish that the interests of an organization coincide with those of the broader society in which it operates.

The distinction is especially important when the same institutions participate in producing the technology, investigating its risks, communicating those risks to the public, and influencing the regulatory environment under which they operate.

The contemporary artificial intelligence industry has articulated ambitious commitments to human welfare. OpenAI's Charter, for example, describes humanity as the ultimate beneficiary of its mission \cite{openai2018}.

Such commitments may be genuine. Their sincerity, however, is not the central question.

The institutional question is whether the mechanisms governing these organizations are sufficient to ensure that their behavior remains consistent with their declared commitments when economic incentives, competitive pressures, or strategic interests point in different directions.

This question does not require an assumption of individual dishonesty.

An organization composed of genuinely well-intentioned individuals may nevertheless produce outcomes that reflect competitive incentives, capital requirements, organizational survival, and asymmetric access to political influence.

The possibility of regulatory capture has long been recognized in economic research \cite{stigler1971}. More recently, Metcalf \cite{metcalf2026} has examined the specific susceptibility of AI safety regulation to such dynamics.

Similarly, Wagner \cite{wagner2018} has discussed the possibility that ethical discourse may function as an alternative to enforceable regulation.

These observations introduce a particularly uncomfortable possibility: the discourse surrounding AI alignment may itself become an instrument through which institutional legitimacy is constructed.

AI developers may influence how an alignment problem is defined, which risks receive priority, and which interventions are considered legitimate. This influence concerns both the technology and the representation of its consequences.

This is not an allegation that contemporary AI companies are reproducing the fraudulent practices historically documented in the tobacco industry. Such a claim would require independent empirical evidence.

Nor are the two industries equivalent in their social benefits, risk profiles, or historical development.

The analogy concerns institutional mechanisms: economic incentives, scientific authority, public narratives, and the distribution of power to determine acceptable risks. Abdalla and Abdalla \cite{abdalla2021} have previously compared Big Tobacco and Big Tech in examining industry influence on academic research. Here the tobacco precedent serves the narrower distinction between declared benevolence and independently supported assurance.

The tobacco precedent suggests that confidence in benevolent intentions should not substitute for institutional arrangements capable of independently evaluating organizational behavior.

It also suggests that the expertise required to create a transformative technology may differ from the expertise required to understand the political and economic mechanisms through which that technology becomes socially legitimate.

An AI researcher may possess exceptional computational expertise without necessarily possessing a corresponding understanding of lobbying, regulatory capture, public persuasion, or institutional conflicts of interest.

The governance of consequential technologies therefore requires institutional and political competencies alongside computational expertise.

\shift{3}{Declared benevolence as a basis for institutional confidence.}{Public commitments suffice to establish accountable behavior.}{Intentions interacting with incentives, constraints, and power.}{Compare commitments with deployment decisions, independent assessments, and enforceable obligations.}{Tobacco history identifies a mechanism to investigate; it is not evidence of equivalent AI-industry conduct.}
The lesson is not that artificial intelligence developers necessarily have undesirable intentions.

It is that desirable intentions are an insufficient governance mechanism.

Within this broader institutional assessment, the \emph{institutional alignment gap} denotes a possible divergence between an organization's declared public commitments and decisions shaped by its incentives and constraints. A gap must be assessed through decisions and outcomes; competitive incentives alone do not demonstrate one.
\proposition{3}{Institutional alignment gap}{Declared public commitments alone cannot establish that an institution's decisions will remain consistent with those commitments under conflicting incentives.}
The \emph{benevolence--assurance distinction} separates an actor's stated intentions from evidence and arrangements supporting bounded claims about safety and accountability.
\proposition{4}{Benevolence--assurance}{Benevolent intentions alone are insufficient evidence of system safety or institutional accountability.}
P3 concerns whether institutional conduct remains consistent with declared commitments under competing incentives. P4 concerns the evidence needed to justify confidence in system safety or institutional accountability. A sincere commitment can therefore leave both questions open.

Independent evaluation can strengthen assurance within its stated scope. Its credibility depends on relevant expertise, sufficient access to examine the claims being made, and routes through which findings can inform deployment decisions. Organizational separation alone does not establish these conditions. External evaluators remain subject to conflicts of interest and capture, so their incentives and limitations also require scrutiny.

\section{Safety Is Not a Master Plan}
A city requires fire prevention, structural engineering standards, emergency services, traffic regulations, and public safety mechanisms. It also requires a master plan.

These two categories of institutional activity are related, but they serve different purposes.

Safety mechanisms establish conditions under which the city can operate without exposing its inhabitants to unacceptable levels of harm.

A master plan determines how the city will develop, how its territory will be occupied, which activities will be encouraged, and how competing interests will be accommodated.

The master plan necessarily incorporates normative decisions.

Should urban development prioritize public transportation or private mobility? Population density or neighborhood preservation? Commercial expansion or affordable housing?

These questions cannot be resolved exclusively through structural engineering.

The expertise required to determine whether a building is safe does not automatically confer the authority to determine what kind of city should be constructed.

Rittel and Webber's account of wicked problems in urban and social planning \cite{rittel1973} provides a basis for this analogy. They argued that many societal problems differ fundamentally from conventional engineering problems because they resist definitive formulation and involve competing objectives without universally accepted criteria of resolution.

A city does not need to resolve all its social contradictions before constructing buildings or maintaining infrastructure.

It does, however, require institutional processes through which those contradictions can be addressed.

The master plan is consequently not a permanent solution to the problem of urban development. It constitutes a provisional arrangement, subject to revision as demographic conditions, social preferences, political priorities, and economic circumstances evolve.

AI alignment may benefit from a similar distinction.

Operational safety concerns the identification, prevention, detection, and mitigation of harmful behaviors. The normative dimension of alignment concerns the objectives, values, and interests that should inform the behavior of the system.

Both involve technical and normative judgments, and their boundaries are not absolute. Determining which risks are acceptable, for instance, necessarily involves social choices.

Nevertheless, distinguishing their primary functions is analytically useful.

Technical expertise may establish whether a particular system can satisfy a given restriction. It cannot independently establish whether that restriction constitutes a legitimate societal objective.

Conflating these functions risks transforming technical competence into an implicit claim of normative authority.

\shift{4}{Safety and societal purpose as one technical task.}{Expertise in reducing harm confers authority over social ends.}{Operational protection and contestable social planning.}{Separate evidence about safeguards from justification of objectives and acceptable risks.}{Safety thresholds are themselves normative; planning institutions can also exclude affected groups.}
The absence of a universally accepted ideal society does not, on its own, decide whether a particular AI system should be developed or deployed. Specific risks can still justify restriction or nondeployment.

AI development requires institutional mechanisms through which its consequences can be evaluated, negotiated, and constrained.

Just as a city requires both safety regulations and a master plan, AI requires both technical safety mechanisms and processes for determining the social purposes those mechanisms should serve.

One cannot substitute for the other.

\section{From Cure to Management}
Distinguishing operational safeguards from societal purposes leaves a further question: how should interventions be revised as risks and deployment conditions change? Oncology offers a methodological analogy for examining that problem.

Cancer is not a single disease. It encompasses a heterogeneous family of diseases involving different biological mechanisms, progression patterns, environmental interactions, and responses to intervention.

Modern oncology has developed increasingly detailed representations of these mechanisms. The hallmarks-of-cancer framework, for instance, organizes the complexity of malignant disease around underlying biological capabilities and processes \cite{hanahan2022}.

These representations have supported increasingly differentiated approaches to diagnosis, prevention, treatment, and monitoring.

Oncology has not required a complete understanding of every mechanism associated with cancer before developing clinically useful interventions.

Instead, it has established methods for operating under incomplete knowledge.

Some cancers can be cured. Others can be controlled for extended periods. In other situations, available interventions remain inadequate.

The discipline distinguishes these conditions rather than assuming that all forms of cancer must yield to a single therapeutic principle.

Its methodological maturity is reflected in the development of diagnostic criteria, biomarkers, risk stratification, combination therapies, longitudinal monitoring, and protocols that evolve in response to evidence.

Adaptive therapy further illustrates the possibility of dynamically modifying interventions in response to changes in the underlying system rather than assuming that a fixed intervention will remain optimal indefinitely \cite{gatenby2009}.

AI alignment could be reconsidered through this methodological representation.

Instead of treating misalignment as a singular condition requiring a universal solution, it may be more productive to identify families of mechanisms through which harmful or undesirable behavior emerges.

These might include specification errors, failures of generalization, reward manipulation, unauthorized tool use, inadequate supervision, deployment-specific failures, and institutional conflicts of interest.

Amodei et al. \cite{amodei2016} organize AI accident risks into specific research problems. This provides a precedent for decomposing risks by mechanism. The oncology analogy extends this decomposition into a broader representation of continuous and adaptive intervention.

Under this representation, safety becomes dependent on the characteristics of the system, its deployment environment, its operational capabilities, and the evidence available regarding specific mechanisms of failure.

Interventions may consequently occur at multiple levels:
\begin{itemize}
\item Training and behavioral optimization.
\item Predeployment evaluation and risk stratification.
\item External verification and operational constraints.
\item Continuous monitoring and incident detection.
\item Revision or withdrawal of capabilities following new evidence.
\end{itemize}
The objective is not necessarily to produce an artificial intelligence system that can be declared universally aligned.

It is to establish increasingly reliable mechanisms for managing identified risks under specified conditions.

The analogy has an important limitation. Cancer is a biological phenomenon, whereas some forms of AI misalignment arise from disagreements among legitimate social interests.

Human disagreements must not be represented as pathological conditions requiring elimination.

The transfer from oncology is methodological rather than moral.

What oncology offers is a representation of heterogeneous, partially understood, dynamically evolving risks, together with a scientific tradition of developing differentiated interventions under uncertainty.

\shift{5}{Misalignment as a single condition awaiting a cure.}{One intervention can settle heterogeneous and evolving risks.}{Mechanism-specific assessment and adaptive intervention.}{Specify failure mechanisms, evidence requirements, monitoring, and withdrawal conditions.}{Clinical success does not validate AI interventions; social disagreement is not pathology.}
This shift directs attention to which failure mechanisms are understood, which interventions work under stated conditions, and how emerging failures can be detected.

\emph{Adaptive alignment governance} here denotes a recurring process of identifying risk mechanisms, assigning responsibility, choosing interventions, monitoring outcomes, and revising or withdrawing interventions when evidence changes.
\proposition{5}{Adaptive governance}{Where risk mechanisms and deployment conditions differ or change, assurance requires evidence specific to those mechanisms and conditions, with provisions for reassessment.}
This principle does not entail that every risk can be managed acceptably. Monitoring must be paired with authority to pause or withdraw deployment when evidence is inadequate or limits are exceeded. Adaptive intervention also depends on failures being observable and on action being possible before unacceptable harm occurs. Where these conditions cannot be supported, monitoring alone cannot justify deployment. Legitimate objective-setting does not remove the need for technical evidence that safeguards can constrain the system.

\section{Beyond the AI Mirror: A Dialogue with Shannon Vallor}
The preceding shifts examine how objectives are selected and risks managed. Vallor's \emph{The AI Mirror} \cite{vallor2024} connects these questions to human agency and the social practices reflected by AI.

Vallor challenges representations of artificial intelligence that encourage us to understand contemporary systems primarily as emerging artificial minds. She instead proposes that they may be more productively understood as mirrors reflecting human practices, histories, values, and limitations.

Importantly, these mirrors are not necessarily faithful or neutral.

They can magnify some aspects of human behavior, distort others, and reproduce patterns that societies might otherwise wish to overcome.

This representation redirects attention from the question of what artificial intelligence might become toward the question of what human beings and institutions are becoming through their relationship with artificial intelligence.

In her discussion of the bootstrapping problem, Vallor explicitly addresses the difficulty of redirecting technological development toward more humane objectives when prevailing models of innovation and excellence have themselves contributed to existing societal problems.

She also asks whose values should guide that transformation.

Vallor's account connects moral philosophy, human agency, and the cultivation of virtues with the commercial and political pressures shaping AI development.

The mirror metaphor helps explain how artificial intelligence reflects the societies that produce it. The institutional questions developed here concern how particular actors acquire power over that reflection and how affected groups can contest its direction.

Who selects the material from which the mirror is constructed?

Who determines which features it magnifies?

Who establishes the distortions that are considered acceptable?

And who possesses the authority to modify those properties?

The question of who can modify the reflection also concerns the policies through which responses are served. Camargo's \emph{The Invisible Editorial Layer} \cite{camargo2026} distinguishes these inference policies from the foundation model. Its attribution analysis limits what black-box behavior alone can establish about the responsible layer. Here that distinction motivates inspecting deployment decisions alongside training objectives; it does not demonstrate undisclosed steering by any particular provider.

These questions become especially relevant when the mirror is no longer merely reflective but participates in structuring economic activity, cultural production, access to information, and institutional decision-making.

In that context, artificial intelligence becomes both a product of existing social structures and a mechanism through which those structures may be reproduced or transformed.

Vallor's use of the mirror constitutes a representational shift away from the prevailing image of artificial intelligence as an autonomous artificial mind.

The published abstract for her NeurIPS 2026 invited talk, \emph{The Knowledge Box: AI and Epistemic Dispossession}, contrasts promised knowledge abundance with epistemic dispossession \cite{vallor2026}. That contrast supports a question about control over knowledge; the abstract alone does not establish the effects or prevalence of such control.

Vallor's mirror and the shifts developed here illustrate how changing the conceptual representation of artificial intelligence may reveal questions that would otherwise remain obscured.

The following record is this article's institutional extension of the mirror metaphor, rather than a summary of Vallor's position.

\shift{6}{AI as an isolated artifact requiring behavioral correction.}{System behavior can be understood independently of its social setting.}{A deployed sociotechnical system shaped by institutional feedback.}{Inspect how training, inference policies, use, and impacts alter whose perspectives are represented.}{The mirror is a heuristic; institutional explanation does not replace technical analysis.}
The dialogue with Vallor does not establish that the philosophical and sociological representations are equivalent.

It suggests that their interaction may provide a broader understanding of the problem than either representation considered independently.

\section{Who Aligns the Aligners?}
The representational shifts explored throughout this perspective do not produce a definitive solution to AI alignment.

Their purpose is to keep questions of authority, incentives, and revision visible alongside questions of technical performance. A formulation confined to matching would leave these questions unresolved.

These representations motivate two interacting objects of scrutiny: AI systems and the institutions that govern their objectives. One assessment concerns behavior under specified objectives; the other concerns the processes that authorize and revise those objectives.

The second assessment cannot be assumed merely because the first receives substantial scientific attention. Assessing those procedures requires asking whether affected groups can challenge criteria, obtain reasons for decisions, and seek their reconsideration. The formal existence of consultation or appeal does not, by itself, establish that such opportunities are effective or fairly distributed.

Figure~\ref{fig:dual} summarizes these interacting objects of evaluation.

The contemporary AI industry frequently concentrates several functions within the same organizations: technological invention, commercial deployment, investigation of safety, and participation in the definition of acceptable risks.

These functions are not inherently incompatible. Their concentration does, however, create institutional conditions under which conflicts of interest may emerge.

Demis Hassabis has also called for external scrutiny. At the Nobel Prize Dialogue held at the Royal Society in London on May 26, 2026, he asked whether guardrails could constrain increasingly autonomous and capable systems ``to what we originally intended'' \cite{hassabis2026}. He suggested that research on this question might be better undertaken in academia or civil society than by technology companies ``marking their own homework.'' He also expressed optimism based on the steerability of current systems while emphasizing that alignment remains an unsolved problem. His observation concerns both the difficulty of technical control and the independence of its evaluation. The institutional question developed here is complementary: who is authorized to define the intentions to be implemented, and how can those intentions be contested or revised?

A governance framework informed by the representations explored in this article would therefore emphasize independent evaluation, transparency regarding institutional incentives, contestability of normative decisions, differentiated risk assessment, continuous monitoring, and enforceable accountability.

The details of such mechanisms will necessarily vary across jurisdictions, applications, and technological capabilities.

This perspective does not propose a complete regulatory architecture. Its purpose is to clarify why such an architecture cannot be derived exclusively from advances in computational alignment.

\shift{7}{Alignment of AI with humanity as one task.}{Technical alignment implies accountable objective-setting institutions.}{Interacting technical and institutional alignment.}{Evaluate matching and objective-setting governance separately, then inspect their feedback.}{The framework does not select a legitimate institution or establish that proposed safeguards work.}

\clearpage
\subsection{What the representational shifts reveal}
\begin{table}[H]
\caption{Seven selected framings and their investigative consequences. The numbering corresponds to the shift records in the text; their assumptions and limits appear in the individual records. These are framings examined by the argument, not a taxonomy of alignment research.}
\label{tab:shifts}
\centering
\small
\setlength{\tabcolsep}{6pt}
\renewcommand{\arraystretch}{1.45}
\rowcolors{2}{AcademicPale}{white}
\renewcommand{\tabularxcolumn}[1]{m{#1}}
\begin{tabularx}{\linewidth}{@{}>{\centering\arraybackslash\sffamily\bfseries\color{AcademicGray}}m{0.35cm}>{\raggedright\arraybackslash}X>{\raggedright\arraybackslash}X>{\raggedright\arraybackslash}X@{}}
\toprule
\rowcolor{white}
 & \textsf{\textbf{Original representation}} & \textsf{\textbf{Alternative representation}} & \textsf{\textbf{Investigative consequence}} \\
\midrule
1 & Predominantly computational alignment & Definition and matching problems & Separation of normative legitimacy from technical effectiveness \\
2 & A unified set of human values & Competing social agendas & Investigation of power and representation \\
3 & Benevolent institutional intentions & Incentives and organizational behavior & Independent evaluation of institutional commitments \\
4 & Safety as comprehensive alignment & Safety and societal planning & Separation of operational and normative functions \\
5 & A problem awaiting a cure & Heterogeneous and evolving risks & Differentiated and adaptive interventions \\
6 & AI considered apart from its social setting & A sociotechnical artifact & Examination of institutional and human feedback \\
7 & Alignment with humanity treated as one task & Interacting technical and institutional alignment & Accountability of the aligners themselves \\
\bottomrule
\end{tabularx}
\end{table}
The records develop the argument in stages. Definition and matching establish the distinction in P1; plural interests bring representational power into view in P2. The tobacco precedent connects incentives and declared commitments to P3 and P4. Urban planning separates operational safeguards from social purposes, while oncology motivates the conditional reassessment expressed in P5. The dialogue with Vallor links these questions to human agency and control over knowledge.

In the framework, technical assessment asks whether behavior matches a specification under stated conditions. Institutional assessment asks who can authorize, contest, and revise that specification. Their interaction concerns both the feasibility of objectives and the consequences of implementation.

\subsection{Illustrative application}
As an illustrative application, consider an AI assistant used to recommend public services. A review record would identify the eligibility specification, the institution authorizing it, the evidence about system behavior, the means of contestation, and the conditions for revision or withdrawal.

\begingroup\widowpenalty=10000
Suppose tests show that the assistant follows the specification under the tested conditions, but the record identifies no route for affected applicants to challenge the criteria. The technical evidence supports matching within those conditions; it leaves institutional contestability unresolved. Conversely, an authorized specification with an appeal route does not establish reliable implementation without evidence about system behavior. These hypothetical contrasts illustrate how the two assessments can diverge. Neither supplies a deployment verdict without context-specific evidence and authority. This is a proposed use of the framework, not an evaluated case study.
\par\endgroup

\subsection{Limitations}
The perspective has four limits. First, its selected analogies do not constitute a systematic review or causal evidence about AI organizations. Second, the concepts synthesize established concerns and have not been validated as measures or assessment instruments. Third, legitimacy remains disputed: participation, transparency, and independent review can themselves be unequal or captured. Fourth, adaptive management cannot guarantee control of irreversible or poorly observable harms. The framework therefore leaves open which governance arrangements work, for whom, and under which conditions. Evaluating those questions requires comparative institutional evidence beyond this article.

\Needspace{13cm}
\section{Conclusion}
Humanity has learned to administer cities without resolving all their social contradictions. It has developed increasingly effective approaches to heterogeneous diseases without discovering universal cures. It has established institutional mechanisms for managing consequential technologies without eliminating the economic and political conflicts associated with them. AI governance likewise has to address conflicts over objectives, evidence, and authority without assuming that those conflicts can be permanently resolved.

The challenge is not exclusively to develop machines capable of understanding and satisfying human intentions. It is also to develop institutions capable of governing those machines within societies whose intentions are multiple, contradictory, evolving, and unequally represented. An increasingly capable artificial intelligence system may faithfully implement a deeply contested representation of human interests. Its technical success would not eliminate the sociological problem.

The seven shift records make the assumptions, questions, and limits of the comparisons explicit. Propositions P1--P5 condense the distinctions developed through those records, and the Dual Alignment Framework organizes their use around technical and institutional scrutiny. This organization supports examining what each kind of evidence can establish; it does not demonstrate the effectiveness of particular governance arrangements. The practical value of this organization remains a question for comparative institutional assessment.

Neither computational effectiveness nor declared benevolence constitutes sufficient evidence of institutional legitimacy. Alongside asking how artificial intelligence should be aligned with human intentions, we should ask who authorizes those intentions and how the institutions implementing them are held accountable to those they affect.

Good intentions do not prevent fires.

And the institutions creating consequential technologies should not be the sole judges of the purposes and safeguards governing their use.

\clearpage
\bibliographystyle{unsrt}
\bibliography{references}
\end{document}